\documentclass[letterpaper]{article} \usepackage[preprint]{aaai2027}
\usepackage[hyphens]{url}  \usepackage{graphicx}    \usepackage{natbib}  \usepackage{caption} 

\usepackage{booktabs}

\usepackage{algorithm}
\usepackage{algorithmic}

\usepackage{amsmath}
\usepackage{amssymb}
\usepackage{amsthm}

\theoremstyle{remark}

\usepackage{xspace}
\newcommand{\method}{JEPA-SAE\xspace}

\title{Predictive Sparse Autoencoders:\\A JEPA Objective for Mechanistic Interpretability of Time-Series Foundation Models}

\author{
    Mohamed Zaouidi,
    Amel Bouzeghoub,
    Sophie Chabridon
}
\affiliations{
    SAMOVAR, T\'el\'ecom SudParis, Institut Polytechnique de Paris, Palaiseau, France\\
    \{mohamed.zaouidi, amel.bouzeghoub, sophie.chabridon\}@telecom-sudparis.eu
}

\begin{document}

\maketitle

\begin{abstract}
Time-series foundation models (TSFMs) are powerful zero-shot forecasters, yet
their internal mechanisms remain poorly understood.
Sparse autoencoders (SAEs) are a promising method to decompose the internal activations of a large model into human-interpretable features. Existing
SAEs, however, fail to uncover all TSFMs' representations as they reconstruct activations one position
at a time, ignoring the temporal structure that a forecaster's internal state is
designed to carry. We introduce \method{} (Joint-Embedding Predictive Sparse
Autoencoder), which trains a sparse encoder jointly with a latent predictor so
that learned features capture a structure that is temporally predictive. The resulting dictionary reveals
time-series semantics a TSFM carries internally, from the local slopes, extrema, and spikes to the trend and seasonal regime of a whole series. We further adapt the sparse-autoencoder
interpretability toolkit to time-series foundation models and evaluate \method across
a range of forecasting datasets. Results show that joint-embedding prediction improves interpretability  without compromising reconstruction fidelity. \method reveals temporal concepts that are more linearly decodable and more cleanly isolated in sparse latents than in reconstruction-only dictionaries.
\end{abstract}

\section{Introduction}

Time Series Forecasting (TSF) underpins decision making in domains as diverse as energy,
finance, maintenance, healthcare, and climate science~\citep{benidis2022deep, makridakis2020m4}.
To that end, a rich body of forecasting methods has emerged over decades of research, but each
model is typically trained on a single dataset. Inspired by the success of large language models
(LLMs), recent works instead train a single model on heterogeneous corpora spanning many
domains, yielding time-series foundation models (TSFMs) such as TimesFM~\citep{das2024timesfm},
Chronos~\citep{ansari2024chronos}, and Moirai~\citep{woo2024moirai}. These models
forecast zero-shot across series of varying lengths, frequencies, and domains.
A key factor behind these capabilities is the ability to capture temporal dependencies that transfer across otherwise unrelated datasets.

Yet, as with LLMs, capability has outrun understanding: we can measure how accurately a
TSFM forecasts, but not \textit{why} or \textit{how} it makes a particular prediction. A first step toward answering this question is to understand which temporal concepts, such as trends, seasonalities, or
regime structure, the model represents internally, and how these concepts are encoded in its
activations.

Unlike explainers that treat the model as a black box~\citep{bousmina2026causalexplainer, bousmina2026dyncfx}, mechanistic interpretability seeks to explain a model's prediction  by reverse-engineering its internal
computations into human-understandable mechanisms~\citep{bereska2024mechinterp}.
A key obstacle is polysemanticity, whereby individual neurons  respond to multiple
unrelated concepts simultaneously~\citep{elhage2022superposition}, making their activations difficult to interpret.
Sparse autoencoders (SAEs) address this problem by learning an overcomplete sparse dictionary that decomposes model activations into features much closer to individual, human-interpretable concepts~\citep{bricken2023monosemanticity, 
cunningham2023sae}. In large language models, these features expose 
readable structure and support both analysis and control, from probing
what a model encodes to steering its behavior~\citep{templeton2024scaling}.
Most of this progress, however, has been confined to language models, and whether the same methodology transfers to time-series foundation models remains largely unexplored.

A recent study takes a first step toward interpreting TSFMs by training
Top-$k$ SAEs on Chronos,  reporting that the learned features primarily emphasize abrupt dynamics over periodic structure
~\citep{mishra2026chronos}. This result shows that sparse dictionaries can recover meaningful temporal concepts encoded by a TSFM. The reported imbalance, however, points to a limitation of the objective rather than of the TSFM itself. Abrupt events are visible within a single activation, whereas periodic structure could be expressed in how activations evolve from one position to the next, and nothing in the SAE objective constrains this evolution. Such dictionaries therefore explain \emph{what} the model represents, and disregards \emph{how} those representations evolve.
A patch-tokenized TSFM is
causally masked, so the activation at step $t$ is computed from a strict
superset of the inputs available at step $t-1$. The sequence of  input prefixes therefore forms a
causal filtration, and the hidden activations are adapted to it.
A dictionary trained to
reconstruct each activation independently captures only the instantaneous content of
this filtration while discarding its dynamics, the very structure around which a forecaster organizes its internal state. Moreover, independent reconstruction may waste dictionary capacity by representing the same temporal concept across position-shifted latents~\citep{chanin2024absorption}.
Temporal SAEs~\citep{bhalla2025temporal} partially address this limitation by encouraging neighboring latent codes to be similar through a contrastive objective, thereby recovering slower, higher-level features. This objective,
however, penalizes temporal structure that naturally evolves between successive positions, including local extrema, slope changes, and short transients. More fundamentally,  it biases the latent transition toward
the identity, which expresses only persistence. Consider a weekly  seasonal pattern observed at daily resolution. Because the seasonal envelope varies
slowly, contrastive alignment can represent its presence as a persistent feature; a static label
indicating that the pattern exists. What it cannot represent is how the pattern evolves: a fixed phase advance applied each day that closes into a seven-step cycle. The period, the current phase, and the separation of the
cycle's predictable evolution and genuine surprise all   emerge   from this iterative construction, which is precisely the computational structure learned by an autoregressive forecaster. A pairwise similarity objective has no mechanism for representing such dynamics.

\method learns the transition to capture that construction. We train the sparse dictionary
jointly with a latent-dynamics operator $P$ that predicts the encoding of future
activations from the present one, following the joint-embedding predictive
recipe~\citep{lecun2022jepa, assran2023ijepa, bardes2024vjepa}. Rather than
learning sparse features that merely reconstruct individual activations, joint
training drives the encoder toward the temporally predictable component of
the activation trajectory: the objective favors latent directions that both
reconstruct the present activation and help predict the next one. $P$ is
present only during training, not at inference, so at test time \method is a
standard sparse autoencoder and what remains is the imprint the predictive
objective has left on its dictionary.

\paragraph{Contributions.}
\begin{itemize}
\item We introduce \method, a sparse dictionary trained jointly with a
  latent-dynamics operator $P$ that predicts the code of future
  activations, so a latent is kept only if it reconstructs the present
  activation and helps predict the next. $P$ acts during training only,
  at test time \method is a standard sparse autoencoder.
\item We develop an evaluation protocol for dictionaries trained on TSFM
  activations, extending language-model dictionary
  evaluation~\citep{karvonen2024saebench} to forecasting. It covers
  reconstruction fidelity, behavior preservation, concept decodability,
  and targeted ablation.
\item Our evaluation shows that the predictive objective preserves
  reconstruction fidelity and downstream behavior relative to its
  reconstruction-only counterpart, and that concepts are more decodable
  from \method's code than from reconstruction-only dictionaries, most clearly
  under domain shift, where its concepts also remain the most isolated
  under ablation. These results suggest that TSFM activations encode
  slow structure (seasonality, periodicity, trend) alongside fast local
  dynamics, and that reconstruction-only and contrastive objectives can
  under-recover the slow component.
\end{itemize}

\section{Preliminaries}
\label{sec:prelim}

\paragraph{Time-Series Foundation Models.}
A TSFM is a transformer forecaster pretrained on a large, heterogeneous
corpus of time series and applied
zero-shot~\citep{das2024timesfm, liu2024timer, liu2025moirai2}. We consider decoder-only, patch-tokenized TSFMs, the dominant architecture underlying TimesFM, Timer, and Moirai. A univariate context is first
standardized by its window statistics and split into $T$ non-overlapping
patches $\mathbf{x}_t\in\mathbb{R}^{p}$. An embedding and $N$ causally
masked transformer blocks then map the patch sequence to hidden states so $\mathbf{h}^{n}_t$ depends only on patches $\mathbf{x}_{1:t}$.
\begin{equation}
\mathbf{h}^{0}_t = \mathrm{Embed}(\mathbf{x}_t),
\mathbf{h}^{n}_t = \mathrm{Block}^{n}\big(\mathbf{h}^{n-1}_{1:t}\big),
n=1,\dots,N,
\label{eq:tsfm}
\end{equation}
 Finally,
an output head maps $\mathbf{h}^{N}_t$ to a forecast of the next patch, and
pretraining minimizes the next-patch error
$\sum_t \lVert \mathrm{Head}(\mathbf{h}^{N}_t)-\mathbf{x}_{t+1}\rVert_2^2$
or a quantile analog. We write $\mathbf{a}_t\in\mathbb{R}^{d}$ for the
activation collected at a fixed layer of this stack; these activations are
the inputs to the dictionaries below.

\paragraph{Notation.}
All vectors are row vectors. Throughout, $d$ is the activation dimension,
$m\gg d$ the size of sparse autoencoder latent, and $B$ the training batch
size.
Dictionary parameters are
$\mathbf{W}_{\mathrm{enc}}\in\mathbb{R}^{d\times m}$,
$\mathbf{W}_{\mathrm{dec}}\in\mathbb{R}^{m\times d}$,
$\mathbf{b}_{\mathrm{enc}}\in\mathbb{R}^{m}$, and
$\mathbf{b}_{\mathrm{dec}}\in\mathbb{R}^{d}$; the sparse code at position
$t$ is $\mathbf{z}_t\in\mathbb{R}^{m}_{\ge 0}$ and the reconstruction is
$\hat{\mathbf{a}}_t\in\mathbb{R}^{d}$.
We drop the position subscript when it is not needed.

\paragraph{Sparse Autoencoders.}
Superposition packs more concepts than dimensions into an activation
space~\citep{elhage2022superposition}; an SAE
disentangles them by learning an overcomplete dictionary whose sparse code
aligns with individual concepts~\citep{cunningham2023sae,
bricken2023monosemanticity}. The encoder first forms pre-activations
$\mathbf{f}(\mathbf{a})$, a nonlinearity $\psi$ maps them to the
nonnegative code, and the decoder reconstructs the activation from it: so the rows of $\mathbf{W}_{\mathrm{dec}}$, kept at unit norm, are the
dictionary elements and $\mathbf{z}$ holds their coefficients. The standard
SAE takes $\psi=\mathrm{ReLU}$ and balances reconstruction against an $L_1$ sparsity penalty, where $\lambda$ sets the trade-off between fidelity and sparsity.
\begin{align}
\mathbf{f}(\mathbf{a}) &= (\mathbf{a}-\mathbf{b}_{\mathrm{dec}})
   \mathbf{W}_{\mathrm{enc}} + \mathbf{b}_{\mathrm{enc}},
   \label{eq:enc}\\
\mathbf{z} &= \psi\big(\mathbf{f}(\mathbf{a})\big),
\hat{\mathbf{a}} = \mathbf{z}\,\mathbf{W}_{\mathrm{dec}} + \mathbf{b}_{\mathrm{dec}},
   \label{eq:dec}
\end{align}

\begin{equation}
\mathcal{L}_{\mathrm{SAE}}
   = \underbrace{\lVert \mathbf{a}-\hat{\mathbf{a}}\rVert_2^2}_{\text{reconstruction}}
   \;+\; \lambda\,\underbrace{\lVert \mathbf{z}\rVert_1}_{\text{sparsity}} ,
   \label{eq:saeloss}
\end{equation}

\paragraph{Top-$k$ and BatchTopK.}
Top-$k$ SAEs~\citep{gao2024topk} replace the penalty with a constraint:
$\psi$ keeps the $k$ largest pre-activations after the ReLU and zeroes
the rest, so $\lVert\mathbf{z}\rVert_0\le k$ holds by construction and the
$\lambda$ term disappears from Eq.~\eqref{eq:saeloss}. BatchTopK~\citep{bussmann2024batchtopk} applies
the constraint jointly over a batch: it keeps the $kB$ largest
pre-activations across all $B$ activations, so $k$ is enforced only on
average and each position uses as many latents as it needs.

\paragraph{Nested Dictionaries and Absorption.}
Large dictionaries suffer \emph{feature absorption}: a latent tracking a
general concept stops firing on inputs where a more specific latent also
fires, so the general feature's role is absorbed and the code no longer
reflects the concept hierarchy~\citep{chanin2024absorption}. Matryoshka
SAEs~\citep{bussmann2025matryoshka} mitigate this by nesting. The $m$
latents are ordered into prefixes $m_1<\dots<m_G=m$, and each prefix must
reconstruct the activation on its own,
\begin{equation}
\mathcal{L}_{\mathrm{matry}}
   = \sum_{g=1}^{G}\big\lVert \mathbf{a}
   - \mathbf{z}_{1:m_g}\mathbf{W}_{\mathrm{dec}}^{1:m_g}
   - \mathbf{b}_{\mathrm{dec}} \big\rVert_2^2 ,
   \label{eq:matry}
\end{equation}
where $\mathbf{z}_{1:m_g}$ is the first $m_g$ entries of the code and
$\mathbf{W}_{\mathrm{dec}}^{1:m_g}$ the matching decoder rows. Nesting
forces early prefixes to carry general structure and later ones to add
detail.

\section{Method}
\label{sec:method}

\begin{figure}[t]
\centering
\includegraphics[width=\columnwidth]{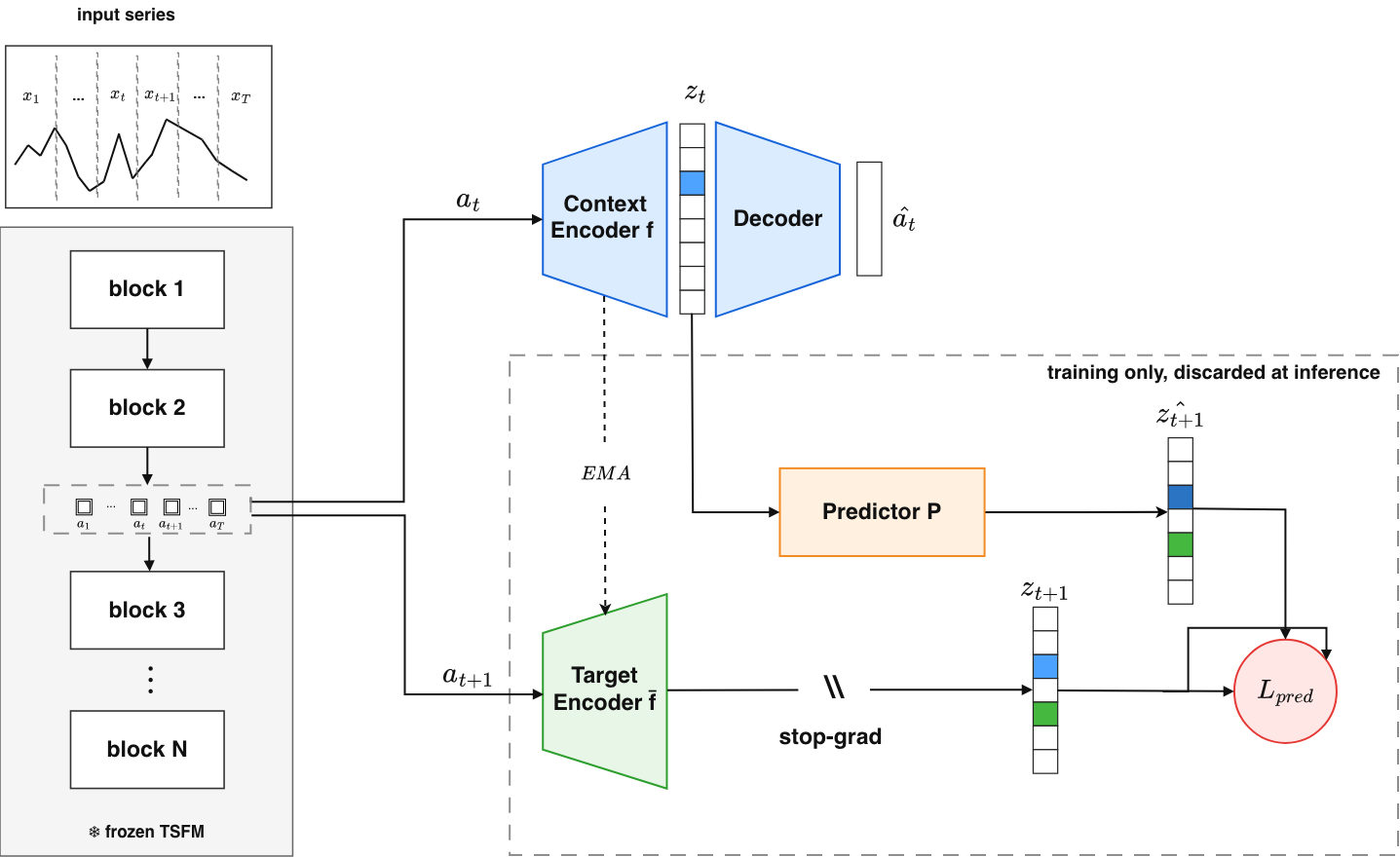}
\caption{\method trains a sparse dictionary jointly with a latent
predictor on activations collected at a fixed layer of a frozen
time-series foundation model. The context encoder and the decoder
reconstruct the activation $\mathbf{a}_t$ through the sparse code
$\mathbf{z}_t$, while the predictor $P$ advances that code by
one position and is matched under an $L_1$ loss to the target code
$\mathbf{z}_{t+1}$, which an exponential-moving-average copy of the
encoder computes from $\mathbf{a}_{t+1}$. The
modules in the dashed region operate only during training, so at
inference \method reduces to a standard sparse autoencoder.}
\label{fig:method}
\end{figure}

\method augments a standard sparse autoencoder with a predictive objective that encourages its representations to preserve temporal dynamics. It involves four modules during training: a context encoder, a
decoder, a target encoder, and a predictor. The
context encoder and the decoder form the dictionary of
Eqs.~\eqref{eq:enc}--\eqref{eq:dec}; the target encoder is an
exponential-moving-average (EMA) copy of the context encoder; the predictor
is a single operator $P:\mathbb{R}^m\to\mathbb{R}^m$. The overall objective
is to make the dictionary temporally predictive. $P$ is trained to predict,
from the \emph{sparse code} at position $t$ produced by the context encoder,
the sparse code at the next position produced by the target encoder. Both
sides of the prediction are therefore codes of the same kind, formed by the
same sparsity nonlinearity $\psi$, so the predictive signal is stated in the
same code space that the dictionary exposes downstream.
The dictionary is the main object used at inference; meanwhile, the target
encoder and $P$ are active only during training. We describe the
dictionary, the predictive objective, the combined training loss, and the
inference contract in turn;
Algorithm in the appendix summarizes one training step.

\subsection{The Dictionary}
\label{sec:dict}

The dictionary is a Matryoshka SAE with BatchTopK sparsity, combining the
nested decomposition of Eq.~\eqref{eq:matry} with the BatchTopK constraint
of the preliminaries. It is applied independently at each position, with
the BatchTopK pool taken over all positions in a batch. The backbone choice is orthogonal to our
contribution, which attaches to any dictionary of the form of
Eqs.~\eqref{eq:enc}--\eqref{eq:dec}.

\subsection{The Predictive Objective}
\label{sec:pred}

Because the transformer stack is causally masked (Eq.~\ref{eq:tsfm}), the
target at $t+1$ integrates a patch from the time series that the state at
$t$ has not seen, so the prediction is a genuine forecasting problem rather
than reconstruction of shared context. We elaborate on the context encoder,
the target encoder, the predictions, and the loss in turn.

\paragraph{Context Encoder.}
The context encoder is the dictionary encoder itself and adds no
parameters. At position $t$ it produces the sparse code
$\mathbf{z}_t=\psi\big(\mathbf{f}(\mathbf{a}_t)\big)$ of
Eqs.~\eqref{eq:enc}--\eqref{eq:dec}, the code the decoder reconstructs
from and the code every downstream analysis reads. Feeding this code to
the predictor ties the predictive objective to the representation the
dictionary exposes, because prediction shapes a latent only through the
value it takes after sparsity selection. Any temporal structure the
objective uncovers must therefore be written into the code itself.

\paragraph{Target Encoder.}
The target encoder $\bar{\mathbf{f}}$ shares the architecture of the context encoder but uses parameters
$\bar{\theta}$, an EMA copy of the encoder parameters
$\theta=(\mathbf{W}_{\mathrm{enc}},\mathbf{b}_{\mathrm{enc}})$. Applied to the
activation at the next position, it produces the prediction
target
\begin{equation}
\mathbf{z}_{t+1} = \psi\big(\bar{\mathbf{f}}(\mathbf{a}_{t+1})\big),
   \qquad \texttt{stopgrad},
   \label{eq:target}
\end{equation}
 namely, the sparse code at position $t+1$ under the dictionary's own sparsity nonlinearity
$\psi$, with gradients flowing exclusively through the context encoder while the target encoder remains fixed by the stop-gradient. The target is sparsified so that the predictor learns to predict the dictionary's output, matching the sparse code it already receives as input.

\paragraph{Predictions.}
The predictor advances the sparse code by one position,
\begin{equation}
\hat{\mathbf{z}}_{t+1} = \psi\big(P(\mathbf{z}_t)\big),
   \label{eq:step}
\end{equation}
yielding the model's estimate of the target $\mathbf{z}_{t+1}$. Applying the sparsity nonlinearity after $P$ guarantees that prediction and target lie in the same space:  both are sparse codes selected by the same BatchTopK rule. The predictive objective therefore compares which latents become active at the next step and with what strength. $P$ is in this sense an operator on the dictionary's code space, carrying
the active set at one position to the active set at the next.

\paragraph{Loss.}
The predictive objective minimizes the residual
$\boldsymbol{\varepsilon}_t=\hat{\mathbf{z}}_{t+1}-\mathbf{z}_{t+1}$ using an $L_1$ penalty.
The $L_1$ loss is less sensitive than a quadratic penalty to a small number of large prediction errors, encouraging these rare events to remain concentrated in the residual rather than being smoothed across many latent dimensions. At each position,
\begin{equation}
\mathcal{L}_{\mathrm{pred}}
   = \big\lVert
       \hat{\mathbf{z}}_{t+1}-\mathbf{z}_{t+1}\big\rVert_1 .
   \label{eq:pred}
\end{equation}

\subsection{Training Objective}
\label{sec:objective}

The training objective combines the dictionary reconstruction loss with the predictive objective and the auxiliary dead-latent loss
$\mathcal{L}_{\mathrm{aux}}$, which
routes the reconstruction residual through inactive latents to revive
them~\citep{gao2024topk},
\begin{equation}
\mathcal{L}
   = \underbrace{
       \lVert \hat{\mathbf{a}}_t-\mathbf{a}_t\rVert_2^2}_{\mathcal{L}_{\mathrm{recon}}}
   \;+\; \alpha\,\mathcal{L}_{\mathrm{pred}}
   \;+\; \mathcal{L}_{\mathrm{aux}} .
   \label{eq:total}
\end{equation}

As in Matryoshka SAEs, $\mathcal{L}_{\mathrm{recon}}$ also carries the prefix reconstructions of
Eq.~\eqref{eq:matry}.
The coefficient $\alpha$ is the only knob balancing the two objectives:
$\alpha=0$ leaves the plain dictionary, and larger values buy predictive
structure at some cost in reconstruction.

\paragraph{Joint Training.}
The dictionary encoder and the predictor are optimized jointly by minimizing
Eq.~\eqref{eq:total}. The predictive loss backpropagates through the sparse code $\mathbf{z}_t$, encouraging the
encoder to learn sparse representations that preserve temporally predictable structure. The target encoder receives no gradients; its parameters are updated only through the EMA rule:
$\bar{\theta}\leftarrow\tau\bar{\theta}+(1-\tau)\theta$.
The predictive objective is therefore only used during training to guide the sparse dictionary toward temporally predictive representations; inference relies exclusively on the trained sparse autoencoder.

\subsection{Inference Contract}
\label{sec:inference}

The predictor $P$ and the EMA target encoder are used only during training to
shape the encoder through the predictive objective of Eq.~\eqref{eq:total}. Both are discarded after training and play no role at inference time.
Inference therefore consists of the standard sparse autoencoder pipeline: each activation is
encoded and decoded using Eqs.~\eqref{eq:enc}--\eqref{eq:dec}. BatchTopK is
replaced by per-position top-$\kappa$ selection
so that sparsity is deterministic and independent of batch composition.
Consequently, \method has exactly the same inference interface as a standard sparse autoencoder, allowing all downstream analyses to be performed under the same interface as the baselines.
 
\section{Related Work}
\label{sec:related}

\paragraph{Sparse Dictionaries for Interpretability.}
Features in superposition motivate decomposing activations into an overcomplete
dictionary~\citep{elhage2022superposition}, and sparse autoencoders recover such
features in language models~\citep{cunningham2023sae, bricken2023monosemanticity,
templeton2024scaling}. A line of work improves the dictionary itself, from $L_1$
penalties to Top-$k$~\citep{gao2024topk}, BatchTopK~\citep{bussmann2024batchtopk},
and Matryoshka~\citep{bussmann2025matryoshka} variants, benchmarked by
SAEBench~\citep{karvonen2024saebench} and refined to reduce feature
absorption~\citep{chanin2024absorption}. These advances improve the quality of sparse dictionaries but continue to treat hidden activations as independent observations rather than successive states of a latent dynamical process.

\paragraph{Interpreting Time-Series Foundation Models.}
\citet{mishra2026chronos} first applies sparse autoencoders to a TSFM, training
reconstruction-only Top-$k$ SAEs on Chronos and using causal ablations to reveal
a depth-dependent hierarchy in which the model emphasizes abrupt-dynamics
detection over periodic structure. TimeSAE~\citep{oublal2026timesae} instead
seeks faithful, distribution-shift-robust explanations of black-box time-series
models. Both recover \emph{static} features from the activations; we instead make how the latents \emph{evolve} part of the objective that learns them.

\paragraph{Temporal Structure in Sparse Autoencoders.}
The closest dictionary-side work adds a contrastive consistency term across
adjacent positions to recover smoother, less local concepts in
language~\citep{bhalla2025temporal}. We differ both in the assumed dynamics and in the application domain: pairwise code alignment biases the latent transition toward the
identity, expressing persistence rather than learned dynamics. By contrast, we learn the transition as a free operator on the causally masked activations of
a time-series foundation model and optimize it jointly with the dictionary that defines its state space. 

\paragraph{Joint-Embedding Predictive Architectures.}
JEPA~\citep{lecun2022jepa} and its image and video instantiations,
I-JEPA~\citep{assran2023ijepa} and V-JEPA~\citep{bardes2024vjepa}, learn
representations by predicting masked targets in a latent space under an EMA
teacher; SparseJEPA~\citep{hartman2025sparsejepa} sparsifies a JEPA encoder for
transfer learning. 
Unlike JEPA, our goal is not to learn a representation but to interpret an existing one. We therefore use the predictive objective only to shape the dictionary during training; the predictor is discarded after optimization, leaving a standard SAE at inference. 
 
\section{Experiments}
\label{sec:experiments}

\providecommand{\phn}{\ensuremath{\square}}

The sparsity-reconstruction frontier says little about whether a
dictionary's latents match the structure the model actually
uses~\citep{gao2024topk, karvonen2024saebench}. We therefore organize this
section around three questions.
\textbf{RQ1:} Does the predictive objective preserve 
reconstruction fidelity and 
the forecaster's 
behavior?
\textbf{RQ2:} 
Does it improve the recovery of interpretable temporal concepts across multiple temporal scales, from fast local dynamics to slow global structure?
\textbf{RQ3:} Does it better isolate those concepts into individual sparse latents?

\subsection{Experimental Setup}

\paragraph{Models.}
We evaluate \method{} on two frozen decoder-only, patch-tokenized TSFMs: Moirai~2.0~\citep{liu2025moirai2} ($d=384$) and
Timer~\citep{liu2024timer} ($d=1024$). For each model, we train separate dictionaries at the residual stream at layers $3$ and $5$, and over a sparsity sweep $k\in\{20,40,80,160\}$.

Unless stated otherwise, all reported results use Moirai~2.0, the residual stream of layer~3 with $k=20$. Additional experiments on Timer, and the complete layer and sparsity sweeps are provided in the appendix.
\paragraph{Datasets.}
We train all dictionaries on LOTSA~\citep{woo2024moirai} and evaluate them
on two corpora: held-out LOTSA and the four ETT electricity-transformer
datasets~\citep{zhou2021informer}, ETTh1/2 hourly
and ETTm1/2 at 15-minute resolution, which are out of distribution. We run
all probing and disentanglement experiments on ETT.

\paragraph{Baselines.}
We compare \method{} with three dictionaries trained on the same activations at
matched $(m,k)$: Top-$k$~\citep{gao2024topk},
Matryoshka BatchTopK~\citep{bussmann2025matryoshka}, and the
contrastive-temporal SAE of~\citet{bhalla2025temporal}. The Matryoshka
BatchTopK baseline is the exact backbone of \method without the predictive
objective, so it doubles as the reconstruction-only control.

\paragraph{Protocol.}
Every baseline is trained on exactly the same activations extracted from the same frozen TSFM, using a common decoder-norm rescaling of the pre-activations.
For each value in the sparsity sweep, all architectures share the same target $k$, so
comparisons are always made at matched sparsity.

\subsection{Training Details}
All experiments use the same optimization settings across baselines to isolate the effect of the predictive objective.
At the headline configuration, dictionaries use $m=6086$ latents at
$d=384$, an expansion factor of $m/d\approx15.8$, and an average sparsity
$k=20$; the Matryoshka variants use $G=3$ nested prefixes
$(m_1,m_2,m_3)=(600,5486,6086)$. For \method the predictive weight is
$\alpha=1$, the predictor $P$ is a single linear map carrying a weight
decay of $10^{-4}$, and the EMA target uses $\tau=0.996$. Every dictionary
is trained with Adam at
learning rate $5\times10^{-3}$, with the auxiliary dead-latent loss of
Eq.~\eqref{eq:total} throughout. All dictionaries are trained on a single
NVIDIA Tesla V100 GPU with 32GB of memory

\subsection{Reconstruction and Forecast Fidelity (RQ1)}
In this experiment we ask whether adding the predictive objective degrades
the reconstruction quality of the dictionary, and, if so, whether any loss of reconstruction
fidelity affects the forecaster's behavior.
We quantify reconstruction fidelity by the mean squared error (MSE), fraction of variance explained (FVE)~\citep{bussmann2025matryoshka,
bhalla2025temporal} and cosine similarity (CS).
MSE and FVE jointly penalize error in both 
direction and magnitude whereas cosine similarity isolates directional agreement by being invariant to scale. 
$\mathrm{FVE}$ measures only how faithfully the activation is reconstructed,
and it does not tell whether the remaining reconstruction error affects the computation downstream of the hook.
We therefore also report Loss
Recovered~\citep{karvonen2024saebench} which measures how well the reconstructed activations preserve the forecaster's behavior. 
Let $\mathbf{y}$ denote the forecast of
the unmodified model, $\hat{\mathbf{y}}$ the forecast with the
reconstruction spliced in at the site, and $\mathbf{y}_0$ the forecast under
the null intervention that zeroes the activation at that site; with $H$ the Huber distance,
$R=\big(H(\mathbf{y}_0,\mathbf{y})-H(\hat{\mathbf{y}},\mathbf{y})\big)
/H(\mathbf{y}_0,\mathbf{y})$. This is the SAEBench definition
$(H^{*}-H_{0})/(H_{\mathrm{orig}}-H_{0})$ specialized to the unmodified forecast as reference 
($H_{\mathrm{orig}}=0$). 
Thus $R=1$ when the reconstruction leaves
the forecaster's behavior unchanged whereas $R=0$ when it preserves no more of that behavior than ablating that activation.
Because every dictionary is
trained on LOTSA, the ETT evaluation is out of distribution and tests
whether the learned directions transfer to an unseen domain rather than
fit only the training distribution.

\begin{figure}[t]
\centering
\includegraphics[width=\linewidth]{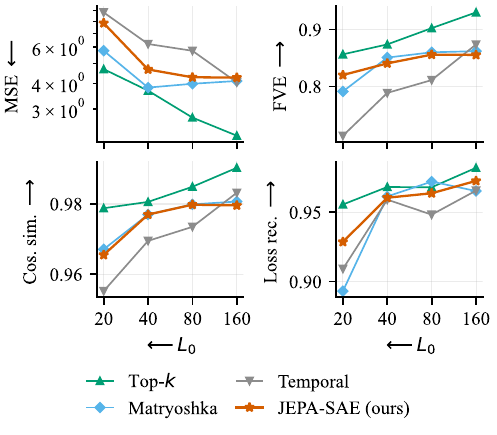}
\caption{Fidelity and Behavior Preservation.
Reconstruction and
loss-recovered metrics on out-of-distribution ETT activations across
sparsity budgets $L_0\in\{20,40,80,160\}$. Arrows mark the improving
direction. \method matches its reconstruction-only Matryoshka backbone
across the sweep and improves on it at the tightest budget.}
\label{fig:fidelity_frontier}
\end{figure}

The predictive objective does not degrade fidelity or behavior (Figure~\ref{fig:fidelity_frontier}). At $L_0=20$, \method reaches an FVE of 0.82 and a loss recovered of 0.93, against 0.79 and 0.89 for the reconstruction-only Matryoshka backbone. At $L_0=40$ the two differ by at most 0.01 on both measures. The contrastive-temporal baseline reaches an FVE of 0.71 at $L_0=20$, 0.11 below \method. Top-$k$ attains the best reconstruction throughout, with a margin over \method at $L_0=20$ of 0.04 in FVE and 0.03 in loss recovered. The objective therefore preserves reconstruction quality and downstream behavior, and at the tightest budget improves both relative to its backbone.

\subsection{Sparse Probing (RQ2)}
RQ2 asks whether the predictive objective improves the recovery of interpretable temporal concepts across multiple temporal scales, from fast local dynamics to slow global structure. We evaluate this property using sparse probing~\citep{gao2024topk, karvonen2024saebench}.
Sparse probing measures whether a concept is concentrated in a small number of the
dictionary's latents. For each
concept, we first rank latents by the difference in their mean activation between
positive and negative examples on the training split and retain the top $k$. We then
fit an $L_1$-regularized logistic probe with a fixed regularization
strength using only these latents~\citep{kantamneni2025saeprobes}. We report held-out AUROC
over $k\in\{1,2,5\}$: small values of $k$ test
whether a concept is carried by a single latent, whereas larger values assess whether it is
distributed across only a few latents. 

\begin{figure}[t]
\centering
\includegraphics[width=\linewidth]{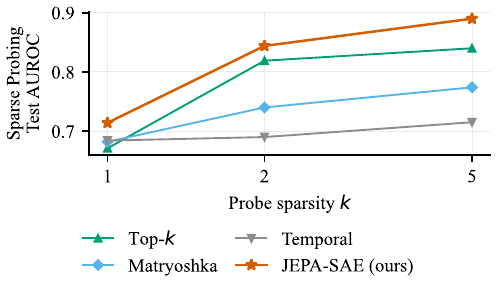}
\caption{Domain-Identity Probing. Probing on LOTSA 
across probe latents $k$.
\method attains the highest score at every $k$.
}
\label{fig:lotsa-probe}
\end{figure}

\paragraph{Domain Identity on LOTSA.}
Each window is labeled by its LOTSA source dataset (traffic, weather, M4,
\dots; $N=16$ classes), an exact metadata label with no estimation error.
We mean-pool the code over the window, then fit a one-vs-rest probe per
class. This tests whether the dictionary separates the coarse generative
regimes the TSFM has internalized, rather than merely reconstructing its activations.
\method attains the highest score at every probe sparsity
(Figure~\ref{fig:lotsa-probe}), reaching 0.71 with a single latent and
0.89 with five, against 0.84 for Top-$k$, 0.77 for the Matryoshka
backbone, and 0.72 for the contrastive-temporal dictionary. Because the
backbone differs from \method only in the predictive objective, the 0.12
gap at $k=5$ shows that the objective concentrates domain identity into
few latents.

\paragraph{Temporal Concepts on ETT.}
We construct nine binary concepts from the raw input windows at two temporal scales.
Five are defined at the patch level, each computed from that patch's own slice:
the sign of the patch slope (steepest-up vs.\ steepest-down quartiles), the
presence of a local maximum or minimum, and the presence of a spike or a
drop. Four are defined at the window level. They are 
computed from the entire input window and probed at the 
boundary token (the last valid position), which under causal attention has
seen the whole window, following the last-token
probing protocol of~\citep{kantamneni2025saeprobes}: seasonality (top vs.\ bottom quartile of the
fraction of spectral power at the known period), periodicity (top vs.\
bottom quartile of the spectral peak ratio, which needs no known period),
and strong upward or downward trend (steepest signed-slope quartile against
deadband-flat windows). We split ETT into whole time blocks so that no
window straddles a probe train/test boundary.
Each of these concepts summarizes the
dynamics of the series at one of two timescales, the local dynamics of a
single patch or the global dynamics of the full window.

Table~\ref{tab:ett-probe} shows \method reaching the best or equal-best
AUROC on every concept except the spike, where all dictionaries sit near
chance. The clearest patch-level separation is the slope, which \method
decodes at 0.94 while the contrastive-temporal baseline, whose alignment
term discourages exactly this local concept, is lowest at 0.84. On the four window-level concepts, \method scores 0.74 to 0.77 and exceeds the next best dictionary by 0.03 to 0.09. The predictive objective across the patch therefore recovers both kinds of structure at once, the local concepts a contrastive objective suppresses and the slow structure a forecaster must carry.

\begin{table*}[t]
\centering
\small
\begin{tabular}{lccccccccc}
\toprule
& \multicolumn{5}{c}{Per patch} & \multicolumn{4}{c}{Per window} \\
\cmidrule(lr){2-6}\cmidrule(lr){7-10}
Dictionary & Slope & Local max & Local min & Spike & Drop
  & Seasonal & Periodic & Trend up & Trend down \\
\midrule
Top-$k$             & 0.86 & 0.69 & 0.66 & 0.52 & 0.52 & 0.61 & 0.57 & 0.54 & 0.63 \\
Matryoshka          & 0.91 & 0.71 & \textbf{0.68} & \textbf{0.55} & 0.53 & 0.67 & 0.63 & 0.66 & 0.71 \\
Temporal            & 0.84 & 0.71 & \textbf{0.68} & 0.54 & \textbf{0.55} & 0.70 & 0.65 & 0.69 & 0.74 \\
\method             & \textbf{0.94} & \textbf{0.73} & \textbf{0.68} & 0.52 & \textbf{0.55} & \textbf{0.75} & \textbf{0.74} & \textbf{0.77} & \textbf{0.77} \\
\bottomrule
\end{tabular}
\caption{Sparse probing of temporal concepts. AUROC on held-out time blocks of out-of-distribution ETT. Patch concepts are read at the patch position, window concepts at the boundary token. \method is best or equal-best on eight of the nine concepts, with the largest margins at the window level.
}
\label{tab:ett-probe}
\end{table*}

\subsection{Targeted Interventions: TPP and SCR (RQ3)}

Probing shows that a concept is decodable, whereas targeted interventions test whether it is \emph{isolated}.
We adapt SAEBench's two intervention metrics to ETT.
For \emph{targeted probe perturbation} (TPP), we rank each latent by its
mean activation times the projection of its decoder direction onto the
concept probe, zero-ablate the highest-ranked latents, and measure the drop in that
concept's probe accuracy (\textit{intended effect}) against the drop averaged over
all other concepts (\textit{unintended effect}). The TPP score is the difference
between the two. For \emph{spurious correlation removal} (SCR), we pair a
dynamic target concept (trend direction or seasonal strength) with a static
nuisance factor (channel identity), train a probe on a split where the two are
correlated, and report the fraction of the spurious reliance removed by
ablating the nuisance latents. For both metrics, higher scores indicate cleaner concept isolation. 

\begin{figure}[t]
\centering
\includegraphics[width=\linewidth]{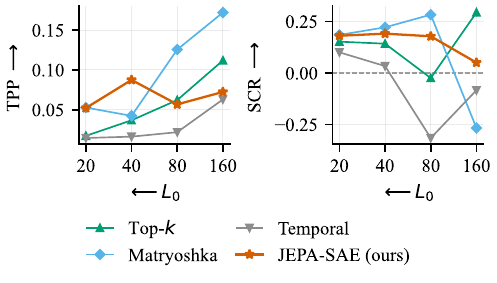}
\caption{Concept Isolation. TPP and SCR on ETT at a fixed
ablation count $n=10$ against the sparsity budget $L_0$. The dashed line
marks $\mathrm{SCR}=0$. \method attains the best TPP at $L_0=40$ and is
the only dictionary whose SCR is positive at every budget.
}
\label{fig:tpp-scr}
\end{figure}

Figure~\ref{fig:tpp-scr} reports both metrics at a fixed ablation count of
ten latents. On TPP, \method matches its Matryoshka backbone at the
tightest budget and doubles it at $L_0=40$, scoring 0.087 against 0.042,
while Top-$k$ and the contrastive-temporal dictionary remain below 0.04 at
both of those budgets. The SCR results
are unambiguous. \method is the only dictionary whose score remains
positive at every budget, holding near 0.18 through $L_0\le80$, whereas
each baseline turns negative somewhere in the sweep, meaning that ablating
its nuisance latents destroys target signal along with the spurious cue.
Negative scores indicate that a dictionary entangles the static channel
signature with the dynamic concept in shared latents, whereas \method
keeps them in separable directions.
Concepts identified in \method's code can therefore be removed cleanly,
which is the operational meaning of isolation.

\subsection{Ablations}

Each ablation changes one element of the predictive objective and keeps
everything else at the headline configuration. Table~\ref{tab:ablations}
reports fidelity together with the slope and periodicity probes of
Table~\ref{tab:ett-probe}, one concept per temporal scale.
\emph{No prediction} sets $\alpha=0$ and recovers the Matryoshka backbone,
which costs 0.04 on slope and 0.10 on periodicity, so the predictive term
is what buys both kinds of structure. \emph{Horizon $t{+}4$} predicts four
positions ahead instead of one and reaches the best periodicity score
(0.76), but loses fidelity (FVE 0.76, loss recovered 0.84), showing that a
longer horizon shifts the code toward slow structure at a real cost.
\emph{Online target} ($\tau=0$) and \emph{past target}, which predicts a
position drawn from before $t$, attain the best FVE (0.84) yet collapse
periodicity to 0.50 and 0.56, so reconstruction quality is not what limits
temporal structure. The past target is already contained in the state at
$t$ under causal masking, and its failure confirms that the benefit comes
from prediction being directed forward rather than from the extra training
signal alone.

\begin{table}[t]
\centering
\small
\begin{tabular}{@{}lcccc@{}}
\toprule
& \multicolumn{2}{c}{Fidelity} & \multicolumn{2}{c}{Probe AUROC} \\
\cmidrule(lr){2-3}\cmidrule(lr){4-5}
Variant & FVE $\uparrow$ & Loss rec. $\uparrow$ & Slope & Periodic \\
\midrule
\method (full)              & 0.82 & 0.93 & 0.94 & 0.74 \\
\midrule
No prediction ($\alpha{=}0$)  & 0.79 & 0.89 & 0.90 & 0.64 \\
Horizon $t{+}4$             & 0.76 & 0.84 & 0.88 & 0.76 \\
Online target ($\tau{=}0$)    & 0.84 & 0.91 & 0.82 & 0.5 \\
Past target (control)       & 0.84 & 0.91 & 0.85 & 0.56 \\
\bottomrule
\end{tabular}
\caption{Ablations of the predictive objective, at the headline
configuration (Moirai~2.0, residual stream of layer~3, $k=20$) evaluated on
out-of-distribution ETT. Slope and Periodic are the sparse-probing concepts
of Table~\ref{tab:ett-probe}. \emph{No prediction} is the
reconstruction-only Matryoshka backbone; \emph{Past target} is a control in
which the prediction target is no longer in the future.
}
\label{tab:ablations}
\end{table}

\section{Conclusion}
\label{sec:conclusion}

We introduced \method, a sparse autoencoder for time-series foundation models
whose dictionary is trained jointly with a latent predictor. The predictor
makes the dynamics of the activation sequence part of the training
signal. Because the code has to support
prediction of the next latent state, the encoder is pushed toward temporally
predictable structure rather than toward whatever happens to reconstruct a
single activation. To evaluate the dictionaries this produces, we adapted an
interpretability suite to time series, pairing reconstruction and
behavior-preservation checks with sparse probing of domain identity and of
temporal factors, and with targeted interventions that test whether a concept
is isolated rather than merely decodable. Across these evaluations, the
predictive objective improves how well concepts are decoded from the code and
how cleanly they can be ablated, at no cost to reconstruction fidelity or
downstream behavior preservation. At inference \method is a standard SAE, so
the existing interpretability toolkit applies unchanged, while the target
encoder, the predictor, and their hyperparameters remain a training-time
cost. Our evaluation still measures interpretability through proxies, and
the probed concepts are computed from the input series, so these results
show that concepts are more decodable and better isolated rather than that
individual latents are easier for a person to read. The study is also
confined to decoder-only, patch-tokenized TSFMs. Future work should
therefore pair these proxies with human or automated feature descriptions
and test whether the objective transfers to other forecaster architectures.
We see this as a step
toward mechanistic accounts of how foundation-model forecasters represent
temporal structure, and toward interpretability objectives that reflect the
computation a model is trained to perform rather than the geometry of a single
activation. 
\section*{Acknowledgments}
This work was funded in whole or in part by the Investment for the Future program under the R\'eCLasSIF project ANR-23-INDF-0006.
Additional support for this research was funded by the CETPartnership, under the Joint Call 2025. The CETPartnership’s research projects are co-funded by the European Commission (Grant Agreement No. 101069750) and the national funding organizations listed on CETP website (https://cetpartnership.eu/about-us/members/).

\bibliography{references}

\end{document}